\documentclass[conference]{IEEEtran}
\IEEEoverridecommandlockouts
\usepackage{cite}
\usepackage{amsmath,amssymb,amsfonts}
\usepackage{algorithmic}
\usepackage{graphicx}
\usepackage{textcomp}
\usepackage{xcolor}
\usepackage{subcaption}
\usepackage{caption}
\usepackage{epstopdf}
\def\BibTeX{{\rm B\kern-.05em{\sc i\kern-.025em b}\kern-.08em
    T\kern-.1667em\lower.7ex\hbox{E}\kern-.125emX}}

\begin{document}

\title{Coupled Dynamic Modeling and Robust Swing-Twist Suppression of 8-DOF Multi-Cable Offshore Cranes with an Eccentric Distributed-Mass Beam}

\author{\IEEEauthorblockN{1\textsuperscript{st} Hongjie Zhu}
\IEEEauthorblockA{\textit{Center for Robotics,}\\
\textit{School of Control Science and Engineering}\\
\textit{Shandong University}\\
Shandong Jinan, China\\
202520837@mail.sdu.edu.cn}
\and
\IEEEauthorblockN{2\textsuperscript{nd} Xin Ma\textsuperscript{*}}
\IEEEauthorblockA{\textit{Center for Robotics,}\\
\textit{School of Control Science and Engineering}\\
\textit{Shandong University}\\
Shandong Jinan, China\\
maxin@sdu.edu.cn}
\and
\IEEEauthorblockN{3\textsuperscript{rd} Zizhong Wei\textsuperscript{*}}
\IEEEauthorblockA{\textit{Inspur Academy of}\\
\textit{Science and Technology}\\
Shandong Jinan, China\\
wzz@inspur.com}
}

\maketitle

\begin{abstract}
Transporting a distributed-mass beam (DMB) by offshore cranes is difficult because wave excitations and payload eccentricity cause coupled spatial swing and twist. This paper proposes a coupled dynamic model and composite controller for an 8-DOF multi-cable crane. The model is reformulated as a nominal system plus a lumped wave-induced perturbation. An offline optimal control problem (OCP) generates smooth references and baseline tensions to offset the asymmetric twisting moment. A velocity-tracking super-twisting disturbance observer (STDO) estimates the lumped disturbance without acceleration measurement, and a coupled super-twisting controller (C-STC) drives the actuated crane states to suppress underactuated payload swing and twist. Simulations verify accurate trajectory tracking and attitude stabilization under wave excitation. Noisy-feedback tests further show that the fixed-gain STDO/C-STC maintains bounded tracking performance under velocity noise and small bias.
\end{abstract}


\section{Introduction}

Offshore cranes are widely used for wind-turbine installation, subsea deployment, and cargo transfer \cite{ship_to_ship}. Wave-induced ship motions perturb the crane base and may excite sustained payload swing, leading to collision risk, structural damage, and operation delay. Therefore, active anti-swing control for offshore cranes has received continuous attention \cite{ref1,ref2,ref3}.

Most existing studies simplify the payload as a point mass or a symmetric container \cite{sp}. However, offshore operations often involve distributed-mass beam (DMB) payloads, such as wind-turbine blades and bridge segments \cite{dmb,dmb2,dmb_smc}. Although DMB-induced double-pendulum dynamics have been studied for bridge and overhead cranes \cite{dmb_dp,dp}, offshore DMB payloads also suffer spatial twist owing to wave excitation and large rotational inertia \cite{mr}. Multi-cable mechanisms with auxiliary taglines are therefore used to provide torsional stiffness and attitude constraints \cite{mr1,mr2,mr3,mr4}.

For eccentric DMB payloads, the center of gravity (CG) deviates from the geometric hooking point because of asymmetric structure or uneven loading. This offset produces an unactuated gravitational twisting moment and shifts the static equilibrium, which may cause yaw alignment errors and residual twist. Coupled three-dimensional modeling and control of multi-cable offshore cranes with payload eccentricity and wave excitation remain insufficiently addressed.

This paper proposes an 8-DOF model and hierarchical controller for a multi-cable offshore crane transporting an eccentric DMB. The main contributions are:
\begin{enumerate}
    \item An Euler--Lagrange 8-DOF model is established and reformulated as a nominal model plus a lumped perturbation, so that wave-induced dynamic deviations can be isolated for observer-based compensation.
    
    \item An offline OCP is used to generate constrained nominal state and velocity references, together with baseline cable tensions for compensating the equilibrium shift induced by the CG offset. A velocity-tracking STDO is then designed to estimate the lumped perturbation without acceleration measurement and to assess robustness under velocity noise and bias.
    
    \item A composite STDO-based sliding-mode tracking controller is developed to track the offline nominal trajectory while suppressing under-actuated payload swing and twist. The resulting residual compensation is allocated to the available actuator and cable-tension inputs through a regularized control-allocation scheme.
\end{enumerate}

\section{Dynamic Modeling of the 8-DOF Multi-Cable Offshore Crane}

\subsection{Coordinate Systems and Kinematics}
\begin{figure}[htbp]
    \centering
    \includegraphics[width=0.48\textwidth]{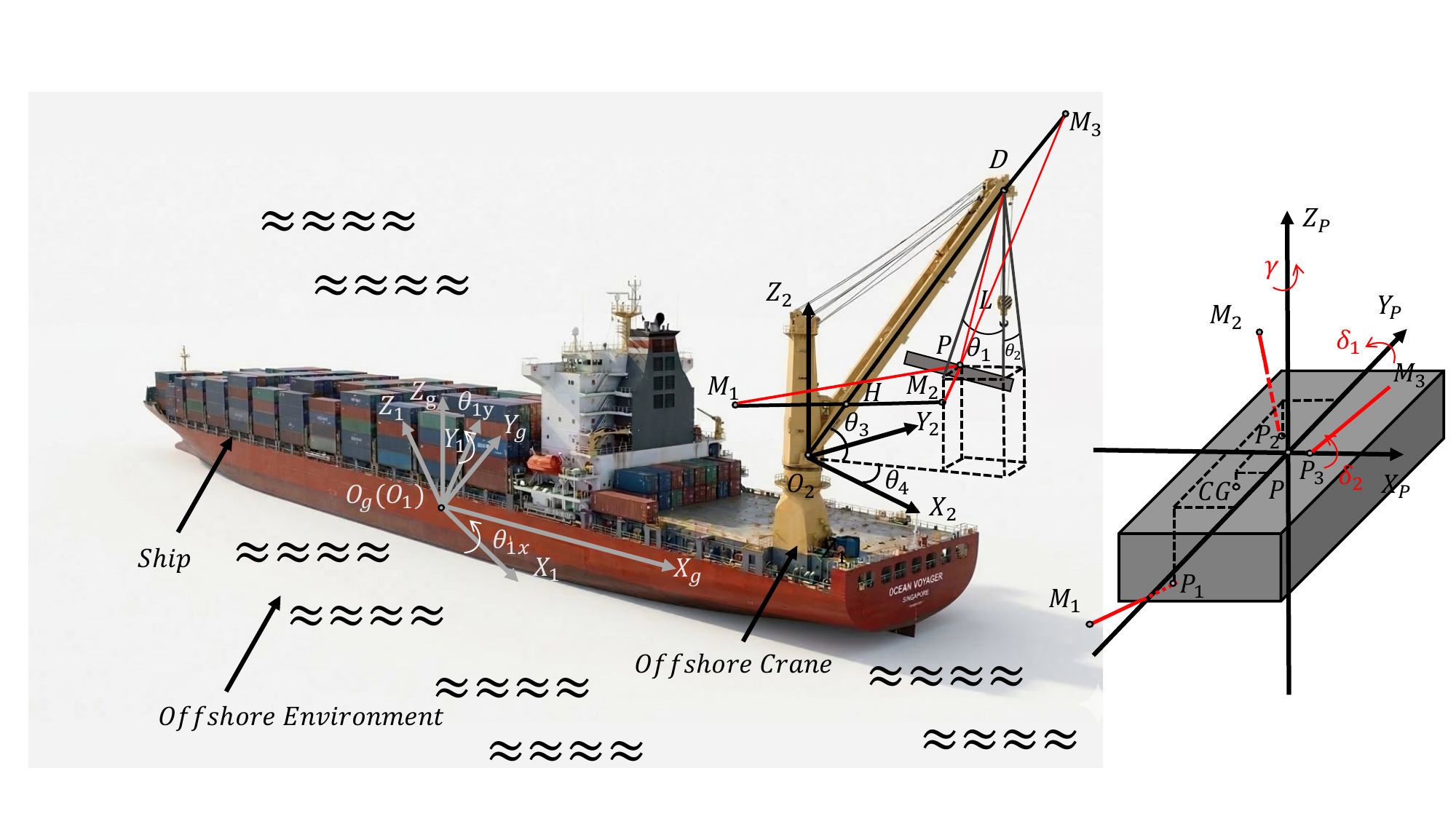}
    \caption{8-DOF multi-cable offshore crane system.}
    \label{fig:model}
\end{figure}

Fig. \ref{fig:model} shows the considered 8-DOF multi-cable offshore crane with an eccentric DMB. Four frames are used: the inertial frame $O_g$, ship frame $O_1$, crane frame $O_2-X_2Y_2Z_2$ with $R_2^1=I$, and payload frame $P-X_mY_mZ_m$. Wave-induced roll and pitch are denoted by $\theta_{1x}(t)$ and $\theta_{1y}(t)$. The attitude transformations are
\begin{equation}
\label{eq:rot_matrix}
\begin{aligned}
R_1^g &= \left(R_y(\theta_{1y})R_x(\theta_{1x})\right)^T, \quad R_2^1=I,\\
R_{\rm load}^g &=R_1^g R_z(\gamma)R_y(\delta_1)R_x(\delta_2),
\end{aligned}
\end{equation}
where $\delta_1$, $\delta_2$, and $\gamma$ are the payload pitch, roll, and yaw angles, respectively.

Let $D$ be the boom tip. Its position in $O_2$ is
$P_D^{O_2}=L_{O_2D}[c_3c_4,\ c_3s_4,\ s_3]^T$, where $c_i=\cos\theta_i$, $s_i=\sin\theta_i$, $L_{O_2D}$ is the boom length, and $\theta_3,\theta_4$ are the boom pitch and rotation angles. Thus $P_D^g=R_1^gP_D^{O_2}$. The main cable vector is
$\boldsymbol l_{\rm rope}=L[s_1c_2,\ s_2,\ -c_1c_2]^T$, where $\theta_1$, $\theta_2$, and $L$ are the radial swing, tangential swing, and rope length. The hooking point is
\begin{equation}
P_P^g=P_D^g+R_1^g\boldsymbol l_{\rm rope}.
\end{equation}

Three auxiliary taglines connect boom-side points $M_i$ to payload attachment points $P_{P_i}^{\rm load}=[a_i,b_i,Z_{\rm load}]^T$ $(i=1,2,3)$. Their global positions are obtained through $R_{\rm load}^g$, and the tagline lengths are $L_i=\|P_{M_i}^g-P_{P_i}^g\|$. The payload CG offset is defined as $P_{\rm CG}^{\rm load}=[c_x,c_y,c_z]^T$.

\subsection{Energy and Generalized Forces}

The generalized coordinate is
\begin{equation}
\boldsymbol q=[\theta_1,\theta_2,\delta_1,\delta_2,\gamma,\theta_3,\theta_4,L]^T.
\end{equation}
The total kinetic energy $T=T_{\rm boom}+T_{\rm load}$ includes
\begin{equation}
\begin{aligned}
T_{\rm boom}=&\frac12m_{\rm boom}\|\boldsymbol v_{\rm boom}\|^2
+\frac12 I_{{\rm boom}\_y}\dot\theta_3^2\\
&+\frac12\dot\theta_4^2
\left(I_{{\rm boom}\_z}\cos^2\theta_3+I_{{\rm boom}\_y}\sin^2\theta_3\right),
\end{aligned}
\end{equation}
and, under the principal-axis attitude representation,
\begin{equation}
T_{\rm load}=\frac12m_1\|\boldsymbol v_{\rm CG}\|^2
+\frac12\left(I_x\dot\delta_1^2+I_y\dot\delta_2^2+I_z\dot\gamma^2\right),
\end{equation}
where $\boldsymbol v_{\rm CG}=\dot P_{\rm CG}^g$ and $I_x,I_y,I_z$ are the payload principal inertias. The potential energy is $V=m_{\rm boom}gZ_{\rm boom}^g+m_1gZ_{\rm CG}^g$, and $\mathcal L=T-V$.

The unit directions of the main cable and taglines are
\begin{equation}
\begin{aligned}
\boldsymbol u_{\rm main}&=\frac{P_D^g-P_P^g}{\|P_D^g-P_P^g\|},\\
\boldsymbol u_i&=\frac{P_{M_i}^g-P_{P_i}^g}{\|P_{M_i}^g-P_{P_i}^g\|},\quad i=1,2,3.
\end{aligned}
\end{equation}
With $J_{(\cdot)}=\partial P_{(\cdot)}^g/\partial\boldsymbol q$, the rope generalized force is
\begin{equation}
\begin{aligned}
\boldsymbol Q_{\rm ropes}=&(J_P-J_D)^T(T_{\rm main}\boldsymbol u_{\rm main})\\
&+\sum_{i=1}^3(J_{P_i}-J_{M_i})^T(T_i\boldsymbol u_i).
\end{aligned}
\end{equation}

\subsection{Nominal Model with Lumped Perturbation}

Define the physical input
$U=[\tau_3,\tau_4,T_{\rm main},T_1,T_2,T_3]^T\in\mathbb R^6$. The Euler--Lagrange dynamics are
\begin{equation}
\label{eq:full_dynamics}
M(\boldsymbol q,t)\ddot{\boldsymbol q}+C(\boldsymbol q,\dot{\boldsymbol q},t)\dot{\boldsymbol q}+G(\boldsymbol q,t)=H(\boldsymbol q)U+D_{\rm ext}.
\end{equation}
Here $M\in\mathbb R^{8\times8}$, $C\in\mathbb R^{8\times8}$, $G\in\mathbb R^8$, $H\in\mathbb R^{8\times6}$, and $D_{\rm ext}\in\mathbb R^8$ denote inertia, Coriolis, gravity, input-effectiveness, and external disturbance terms.

Since $\theta_{1x}(t)$ and $\theta_{1y}(t)$ make $M$, $C$, and $G$ time-varying, zero-wave nominal matrices $M_0$, $C_0$, and $G_0$ are introduced. The dynamics are rewritten as
\begin{equation}
\label{eq:nominal_model}
M_0\ddot{\boldsymbol q}+C_0\dot{\boldsymbol q}+G_0=Q_{nc}+D_{\rm true},
\end{equation}
where $Q_{nc}=H(\boldsymbol q)U$ and
\begin{equation}
\label{eq:lumped_disturbance}
D_{\rm true}=D_{\rm ext}-\Delta M\ddot{\boldsymbol q}-\Delta C\dot{\boldsymbol q}-\Delta G.
\end{equation}
Here $\Delta M=M-M_0$, $\Delta C=C-C_0$, and $\Delta G=G-G_0$. Thus wave-induced model deviations are collected into $D_{\rm true}$ for subsequent observation and compensation.

\section{Composite Control System Design}

The proposed controller follows a plan--observe--regulate structure, including an offline OCP, STDO, and C-STC.

\subsection{Optimal Trajectory Generation}

To avoid cable slack and actuator saturation, the nominal trajectory is generated by the following offline OCP:
\begin{equation}
	\begin{array}{ll}
		\displaystyle 
		\mathop{\min}\limits_{\boldsymbol{x}(\cdot),\,U_{\rm nom}(\cdot),\,t_f}
		& J \\[1mm]
		{\rm s.t.}
		& \dot{\boldsymbol{x}} = f_0(\boldsymbol{x},U_{\rm nom}), \\[1mm]
		& \boldsymbol{x}(0)=\boldsymbol{x}_0,\quad
		\boldsymbol{x}(t_f)=\boldsymbol{x}_f, \\[1mm]
		& \boldsymbol{q}_{\min}\le \boldsymbol{q}(t)\le \boldsymbol{q}_{\max}, \\[1mm]
		& U_{\min}\le U_{\rm nom}(t)\le U_{\max}, \\[1mm]
		& T_{\min}\le T_k(t)\le T_{\max},\quad
		k\in\{{\rm main},1,2,3\},
	\end{array}
	\label{eq:ocp}
\end{equation}

where $\boldsymbol{x}=[\boldsymbol{q}^T,\dot{\boldsymbol{q}}^T]^T$. By solving the OCP with external open source package solver CasADi, the nominal input $U_{\rm nom}(t)$, reference trajectory $\boldsymbol q_{\rm ref}(t)$ and $ \dot{\boldsymbol q}_{\rm ref}(t)$ can be obtained\cite{casadi,casadi2}. The reference acceleration $\ddot{\boldsymbol q}_{\rm ref}(t)$ is then obtained from the nominal system dynamics.

The desired equilibrium states and input are obtained by the static tension-equilibrium analysis of the DMB payload. Specifically, \((\boldsymbol q_s,u_s)\) and \((\boldsymbol q_t,u_t)\) denote the equilibrium state-input pairs corresponding to the initial and target payload positions, respectively. These desired values are then used in the OCP cost function:
\begin{equation}
	\label{eq:ocp_cost_compact}
	J
	=
	W_t t_f
	+
	\sum_{k=1}^{N}
	\left(
	J_{s,k}+J_{e,k}
	\right)\Delta t
	+
	\sum_{k=1}^{N-1}
	J_{r,k}\Delta t ,
\end{equation}
where
\begin{equation}
	\label{eq:ocp_cost_terms_compact}
	\begin{aligned}
		J_{s,k}
		&=
		\left\|
		E_s(\boldsymbol q_k-\boldsymbol q_t)
		\right\|_{Q_s}^{2}
		+
		W_{\rm yaw}(q_{5,k}-q_{7,k})^2
		+
		W_{\dot L}\dot q_{8,k}^{\,2},\\
		J_{e,k}
		&=
		\left\|
		U_k-u_t
		\right\|_{R_e}^{2},\\
		J_{r,k}
		&=
		\left\|
		U_{k+1}-U_k
		\right\|_{R_r}^{2}.
	\end{aligned}
\end{equation}

Here \(E_s\boldsymbol q_k=[q_{1,k},q_{2,k},q_{3,k},q_{4,k}]^T\) selects the main-rope swing angles and payload attitude angles, \(q_{5,k}\) is the payload yaw angle, \(q_{7,k}\) is the crane slewing angle, and \(q_{8,k}=L_k\) is the main-rope length. The vector \(U_k=[\tau_{3,k},\tau_{4,k},T_{{\rm main},k},T_{1,k},T_{2,k},T_{3,k}]^T\) is the physical input at the \(k\)-th shooting interval. $W_t>0$, $W_{\rm yaw}>0$, and $W_{\dot L}>0$ are scalar weights, while $Q_s\succeq 0$, $R_e\succeq 0$, and $R_r\succeq 0$ are weighting matrices.

\subsection{Velocity-Tracking STDO}

Let the equivalent disturbance acceleration be
$d(t)=M_0^{-1}(\boldsymbol q)D_{\rm true}(t)$. The nominal acceleration is defined as
\begin{equation}
\boldsymbol a_0=M_0^{-1}(Q_{nc}-C_0\dot{\boldsymbol q}-G_0).
\end{equation}
For $\boldsymbol e_v=\dot{\boldsymbol q}-\hat{\boldsymbol v}$, the velocity-tracking STDO is
\begin{equation}
\label{eq:stdo}
\begin{cases}
\dot{\hat{\boldsymbol v}}=\boldsymbol a_0+z_1,\\
z_1=K_{o1}|\boldsymbol e_v|^{1/2}{\rm sgn}(\boldsymbol e_v)+z_2,\\
\dot z_2=K_{o2}{\rm sgn}(\boldsymbol e_v),\\
\hat D=M_0(\boldsymbol q)z_1,
\end{cases}
\end{equation}
where $K_{o1},K_{o2}\in\mathbb R^{8\times8}$ are positive diagonal gains. Fixed gains are selected according to the bounded disturbance-derivative assumption and then checked under noisy velocity feedback.

\subsection{C-STC and Control Allocation}

Let $\boldsymbol e=\boldsymbol q-\boldsymbol q_{\rm ref}$. The coupled sliding manifold is
\begin{equation}
\label{eq:sliding}
\boldsymbol S=\dot{\boldsymbol e}+\Lambda\boldsymbol e,\quad
\Lambda=\begin{bmatrix}\Lambda_{uu}&0\\ \Lambda_{au}&\Lambda_{aa}\end{bmatrix}.
\end{equation}
The term $\Lambda_{au}\in\mathbb R^{3\times5}$ couples actuated crane states with payload under-actuated states.

To drive the sliding variable to zero, a super-twisting reaching law is selected as:

\begin{equation}
\label{eq:Qstc}
\begin{aligned}
\boldsymbol Q_{\rm stc}=&M_0(\boldsymbol q)\boldsymbol v_s,\\
\boldsymbol v_s=&-K_p\boldsymbol S-K_{c1}|\boldsymbol S|^{1/2}{\rm sgn}(\boldsymbol S)\\
&-\int_0^tK_{c2}{\rm sgn}(\boldsymbol S)\,d\tau .
\end{aligned}
\end{equation}

The target generalized force can be calculated as
\begin{equation}
\label{eq:Qtarget}
\begin{aligned}
\boldsymbol Q_{\rm tar}=&C_0\dot{\boldsymbol q}+G_0
+M_0(\ddot{\boldsymbol q}_{\rm ref}-\Lambda\dot{\boldsymbol e})\\
&+\boldsymbol Q_{\rm stc}-\hat D.
\end{aligned}
\end{equation}

The actual command is allocated by
\begin{equation}
\label{eq:allocation}
U_{\rm comp}=H^\dagger\boldsymbol Q_{\rm tar},\quad
H^\dagger=(H^TH+\varepsilon I)^{-1}H^T.
\end{equation}

A small $\varepsilon>0$ improves numerical robustness when $H^TH$ is ill-conditioned. 

\subsection{Gain Selection}

For the $i$th observer channel, the gains are chosen under $|\dot d_i(t)|\le L_{Mi}$. Larger $K_{o2,i}$ improves robustness to fast wave variations, whereas $K_{o1,i}$ mainly affects transient convergence; excessive gains may amplify velocity noise. For the C-STC, $K_p$ and $\Lambda$ set the nominal tracking bandwidth, while $K_{c1}$ and $K_{c2}$ are increased until residual disturbances and allocation errors are bounded without violating actuator and cable-tension limits. In practice, these fixed gains can be extended to sea-state-dependent scheduling, e.g., $K=\mathcal G(H_s,T_p)$, where $H_s$ and $T_p$ denote significant wave height and peak period.

\section{Stability Analysis}

\textbf{Theorem 1 (STDO stability).} \textit{Consider the STDO in (\ref{eq:stdo}). If $|\dot d_i(t)|\le L_{Mi}$ \cite{dob2}, sufficiently large $K_{o1}$ and $K_{o2}$ make $\boldsymbol e_v$ and $z_1-d$ converge to zero in finite time under ideal noise-free velocity feedback. Under bounded noise or bias, the estimation errors converge to a bounded neighborhood.}

\textit{Proof.} For channel $i$, define $\zeta_o=[|e_{vi}|^{1/2}{\rm sgn}(e_{vi}),\ e_{di}]^T$. Its error dynamics can be written in the standard super-twisting form $\dot\zeta_o=(2|\zeta_{o1}|)^{-1}A_o\zeta_o+B_o\dot d_i$. With $V_o=\zeta_o^TP_o\zeta_o$ and $P_o>0$, the disturbance-derivative bound gives
\begin{equation}
\dot V_o\le-\frac{1}{2|\zeta_{o1}|}\zeta_o^TQ_o^*\zeta_o
\le-\eta_o V_o^{1/2},\quad \eta_o>0.
\end{equation}

Thus $\zeta_o$ reaches the origin within $T_{\rm obs}\le2V_o^{1/2}(0)/\eta_o$ in the ideal case. Bounded measurement errors yield the corresponding practical boundedness. \hfill $\blacksquare$

\textbf{Theorem 2 (C-STC reachability).} \textit{For the closed-loop system with (\ref{eq:sliding})--(\ref{eq:allocation}), sufficiently large $K_{c1}$ and $K_{c2}$ drive the tracking error to the coupled sliding manifold in finite time, or to a bounded neighborhood when allocation and observer residuals exist.}

\textit{Proof.} Differentiating $\boldsymbol S$ gives
\begin{equation}
\dot{\boldsymbol S}=-K_p\boldsymbol S-K_{c1}|\boldsymbol S|^{1/2}{\rm sgn}(\boldsymbol S)
-\int K_{c2}{\rm sgn}(\boldsymbol S)d\tau+F(t),
\end{equation}
where $F(t)$ collects bounded compensation, observation, and allocation residuals. For each channel, let $\zeta_c=[|S_i|^{1/2}{\rm sgn}(S_i),\sigma_i]^T$, where $\sigma_i=-\int_0^t K_{c2,i}{\rm sgn}(S_i)d\tau$ is the integral super-twisting state. Define $V_c=\zeta_c^TP_c\zeta_c$. Following the super-twisting Lyapunov argument,
\begin{equation}
\dot V_c\le-\frac{\lambda_{\min}(Q_c^*)}{2|\zeta_{c1}|}\|\zeta_c\|^2
\le-\eta_cV_c^{1/2}.
\end{equation}
Therefore $S_i$ reaches zero in finite time in the ideal case. With bounded $F(t)$, the sliding variable and tracking error remain ultimately bounded. \hfill $\blacksquare$

\section{Simulation Results and Discussion}

\subsection{Simulation Setup}

Wave-induced roll and pitch are imposed on the crane base as
$\theta_{1x}(t)=3^\circ\sin(1.0t)$ and $\theta_{1y}(t)=1.5^\circ\sin(1.0t)$. The boom and payload masses are $m_{\rm boom}=3.0$ kg and $m_1=1.5$ kg. To test wave rejection under static-equilibrium shift, an eccentric payload with $c_x=0.05$ m, $c_y=0.1$ m, and $c_z=-0.025$ m is used. Before real-time simulation, the CasADi-based OCP computes the asymmetric equilibrium, smooth nominal references, and baseline anti-slack tensions.

\subsection{Dynamic Response and Observer Validation}

\begin{figure}[t]
    \centering
    \includegraphics[width=0.48\textwidth]{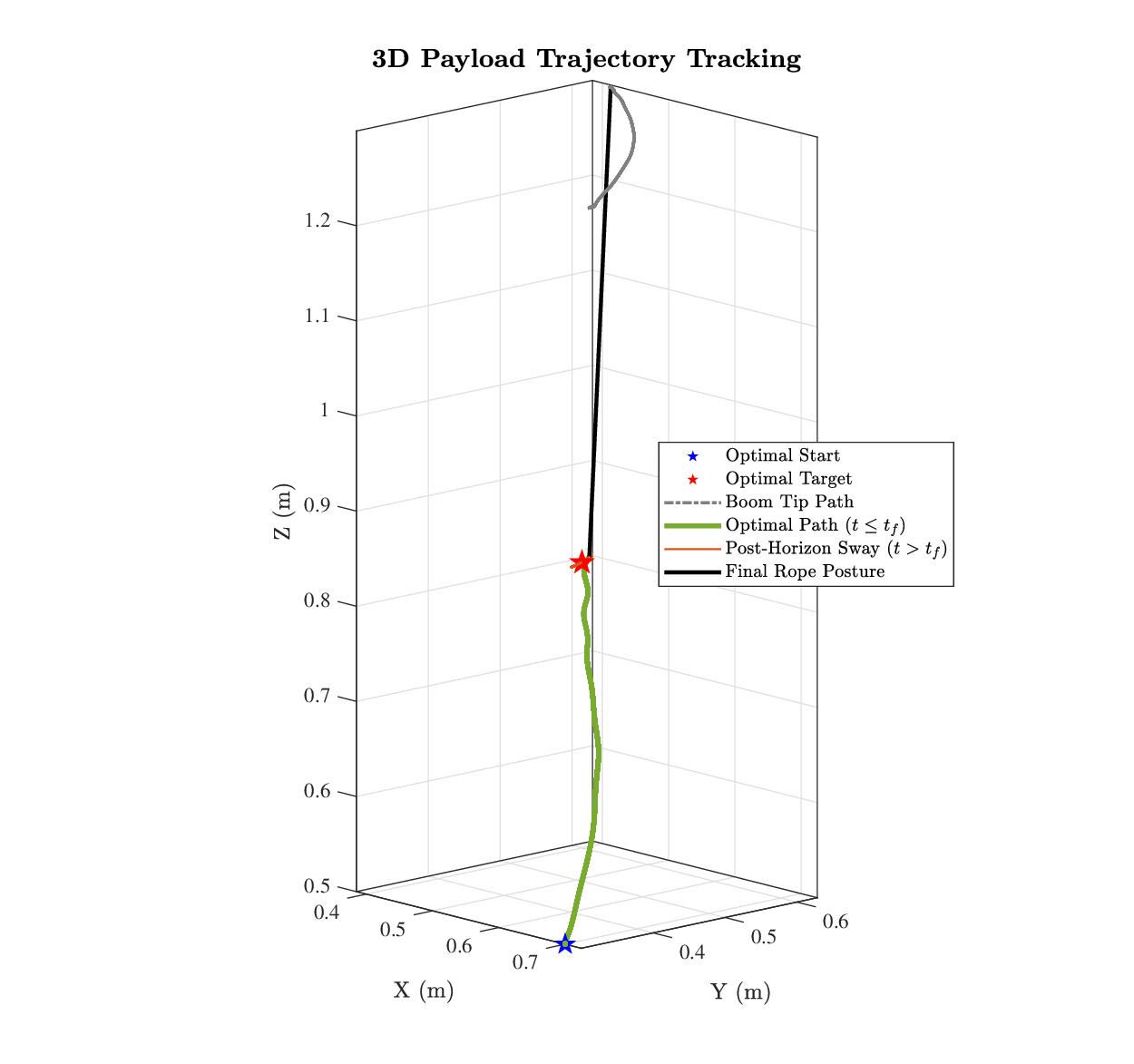}
    \caption{3D spatial trajectory of the eccentric payload.}
    \label{fig:trajectory}
\end{figure}
Fig. \ref{fig:trajectory} shows that the payload follows the desired spatial path without large pendulation under wave excitation.

\begin{figure}[t]
    \centering
    \includegraphics[width=0.48\textwidth]{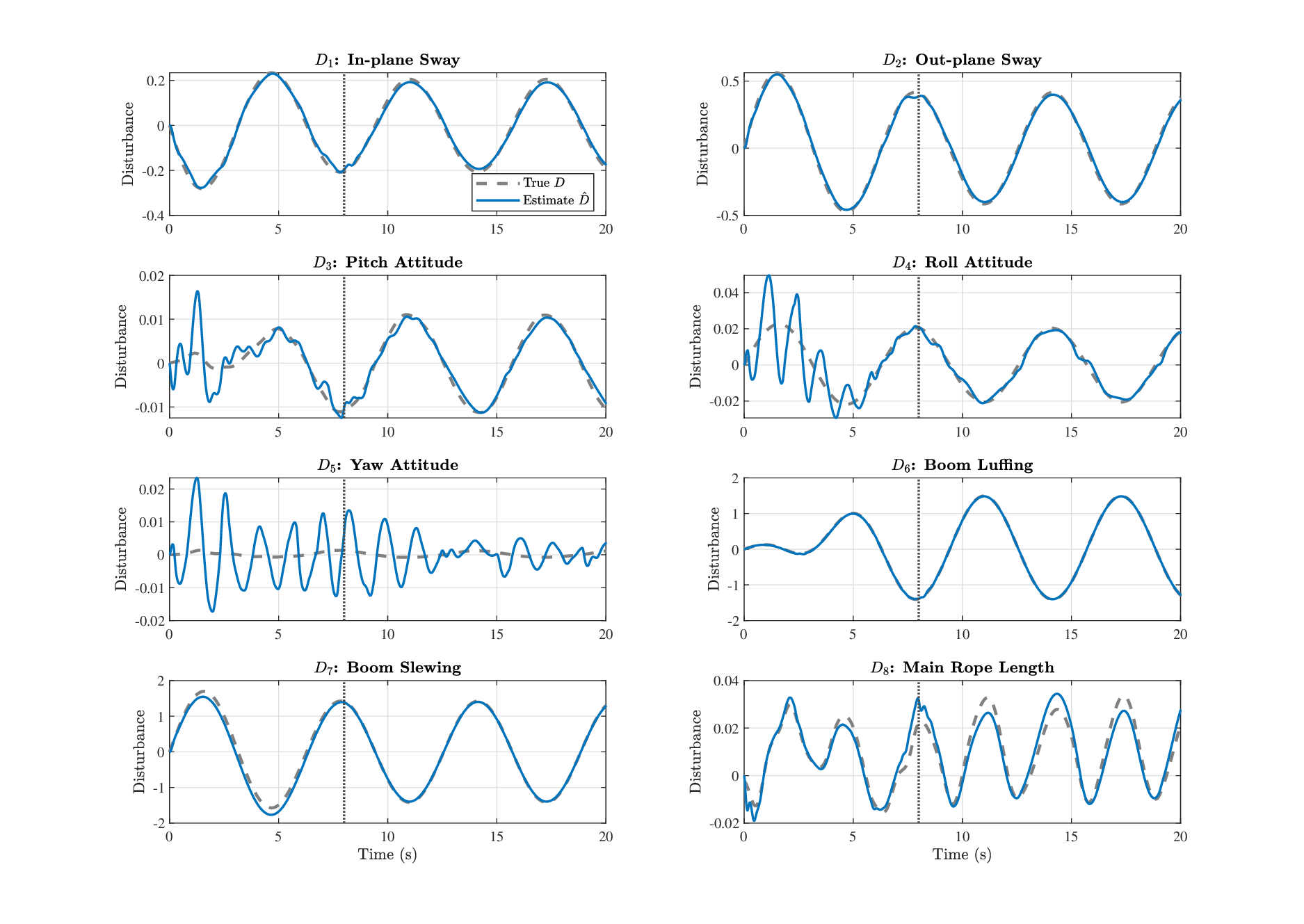}
    \caption{Estimation performance of the STDO.}
    \label{fig:dob}
\end{figure}

Fig. 3 shows that the STDO captures the main trend of the lumped wave perturbation $D_{\rm true}(t)$ in most channels with acceptable phase lag.

\begin{figure}[htbp]
    \centering
    \includegraphics[width=0.48\textwidth]{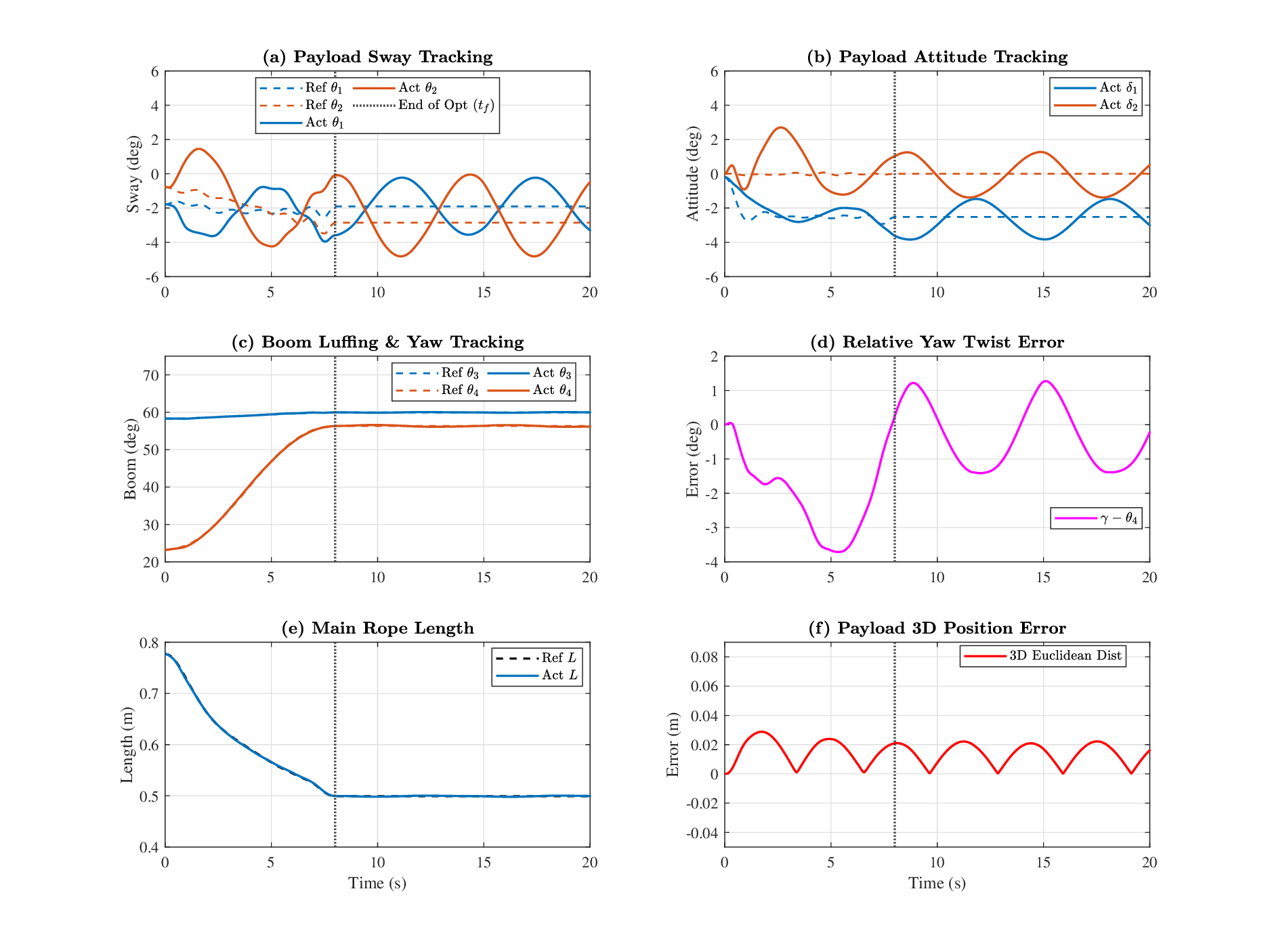}
    \caption{System states: Nominal references (dashed) and closed-loop responses under wave excitation (solid).}
    \label{fig:state}
\end{figure}
Fig. \ref{fig:state} compares the nominal references with the closed-loop states under $3^\circ$ roll and $1.5^\circ$ pitch excitation. The actuated channels track the planned boom pitch, boom rotation, and rope-length trajectories, while the unactuated swing and attitude oscillate within a small range.

\subsection{Noise Robustness Test}

Velocity measurement noise and small constant bias are injected into the feedback channel, while the plant dynamics and wave excitation remain unchanged:
\begin{equation}
\dot{\boldsymbol q}_m(t)=\dot{\boldsymbol q}(t)+\boldsymbol n_v(t)+\boldsymbol b_v,
\end{equation}
where $\boldsymbol n_v(t)$ is zero-mean bounded noise and $\boldsymbol b_v$ is a small bias. Three cases are tested: noise-free feedback, moderate velocity noise, and severe velocity noise with bias.

\begin{figure}[t]
    \centering
    \includegraphics[width=0.48\textwidth]{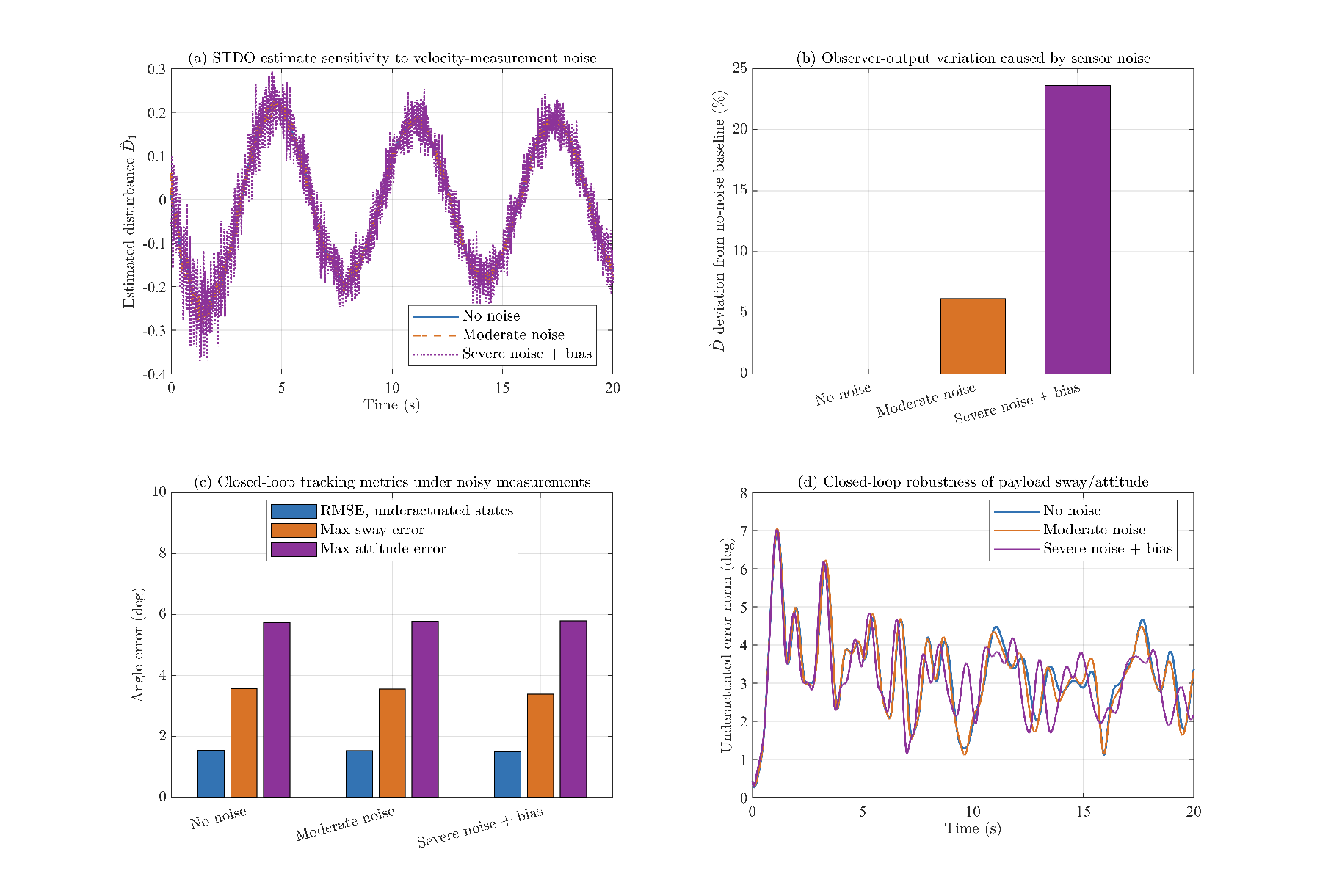}
    \caption{Noise robustness of the fixed-gain STDO/C-STC under velocity noise and bias.}
    \label{fig:noise_robustness}
\end{figure}
As shown in Fig. \ref{fig:noise_robustness}, the relative deviation of the STDO output from the noise-free baseline is about $6.16\%$ under moderate noise and $23.63\%$ under severe noise with bias. The underactuated-state root mean square error (RMSE) changes from $1.548^\circ$ to $1.536^\circ$ and $1.500^\circ$, respectively. The maximum sway error stays below about $3.6^\circ$, and the maximum attitude error remains within about $5.8^\circ$. Hence the fixed-gain STDO causes bounded estimation fluctuation but no evident closed-loop degradation in the tested cases.

\section{Conclusion}
This paper presents a hierarchical composite control strategy for an 8-DOF multi-cable offshore crane carrying an eccentric DMB. An Euler--Lagrange model with wave-induced base motion and CG offset is reformulated as a nominal model plus a lumped perturbation. An offline OCP generates constrained reference trajectories and baseline cable tensions, while a velocity-tracking STDO estimates wave-induced disturbances without acceleration measurement. A coupled sliding-mode controller further suppresses under-actuated payload swing and attitude through regularized control allocation. Simulations demonstrate accurate trajectory tracking, attitude stabilization, and bounded performance under velocity noise and bias.

\end{document}